\documentclass{article}
\usepackage[dblblindworkshop,final]{neurips_2026}
\usepackage[utf8]{inputenc} 
\usepackage[T1]{fontenc}    
\usepackage{hyperref}       
\usepackage{url}            
\usepackage{booktabs}       
\usepackage{amsfonts}       
\usepackage{nicefrac}       
\usepackage{microtype}      
\usepackage{xcolor}         

\usepackage{comment}
\usepackage{amsmath}
\usepackage{amssymb}
\usepackage{natbib}
\usepackage{amssymb}
\usepackage{bm}
\usepackage{caption}
\usepackage{cleveref}
\usepackage{makecell}
\usepackage{graphicx}
\usepackage{multirow}

\title{Text-to-Image Faithfulness Metrics Track Intent, Not Realization}
\workshoptitle{VLM4RWD}

\author{%
  Chayan Malkari\thanks{Co-corresponding authors.} \\
  Bridgewater Raritan High School \\
  \texttt{malkarichayan1@gmail.com} \\
  \And
  Pranav Sai Reddi \\
  Bridgeland High School \\
  \texttt{pranavsai.reddi@gmail.com} \\
  \And
  Akhil Kuchibhotla \\
  Round Rock High School \\
  \texttt{akhilkuchibhotla543@gmail.com} \\
  \And
  Grace Zheng \\
  Phillips Academy \\
  \texttt{gzheng28@andover.edu} \\
  \And
  Ane Zuñiga\footnotemark[1] \\
  Massachusetts Institute of Technology \\
  \texttt{anezu@mit.edu} \\
}

\begin{document}

\maketitle

\begin{abstract}
Text-to-image diffusion models often fail to render what a prompt asks for, and a growing set of faithfulness metrics is used to detect these failures. We show that three widely used metric families (Causal Relevance, cross-attention, VQAScore) agree with human judgment at high rates for the wrong reason: they behave like a predictor that ignores the image and relies on the prompt. This pattern was invisible in prior validation because the baselines used (chance, positional heuristics, attention scrambling) pass whether a metric reads the image or the prompt. We audit cross-attention across two diffusion architectures (UNet via SDXL, MMDiT via FLUX.1-dev), VQAScore (BLIP-VQA-base) on MMDiT, and Causal Relevance on multi-step generation chains (SD1.5), using prompts with person subjects. Our analysis includes an exhaustive sweep over 1,824 head-layer-timestep-quartile combinations (456 head-layer cells $\times$ 4 denoising quartiles) in MMDiT enabled by a custom attention extraction pipeline.  No aggregation of cross-attention rescues it, and Causal Relevance is confounded by a compositional lock in the generation pipeline. On subject-attribute binding, the tested faithfulness metrics track what the prompt requested rather than what the image rendered on the cases where a faithfulness metric is deployed to detect the difference.
\end{abstract}
\section{Introduction}
\label{sec:introduction}

When a text-to-image model generates an image that does not match its prompt, a faithfulness metric should catch the mismatch. Three families of faithfulness metrics are commonly used. Output-based chain metrics such as Causal Relevance in step-by-step generation \citep{coig2025} evaluate whether requested attributes persist through the generation process. Metrics based on cross-attention \citep{tang2022daam, chefer2023attendandexcite, hertz2022prompttoprompt} read out which image regions received attention from which text tokens during denoising. Vision-language-model (VLM) judges such as VQAScore \citep{lin2024vqascore} pose the alignment question to a VLM and take its answer. Each of these metrics has been validated against baselines such as chance, positional heuristics, or attention scrambling, and each shows strong statistical agreement with human judgment on benchmark datasets.

\begin{figure}[t]
    \centering
    \includegraphics[width=0.85\linewidth]{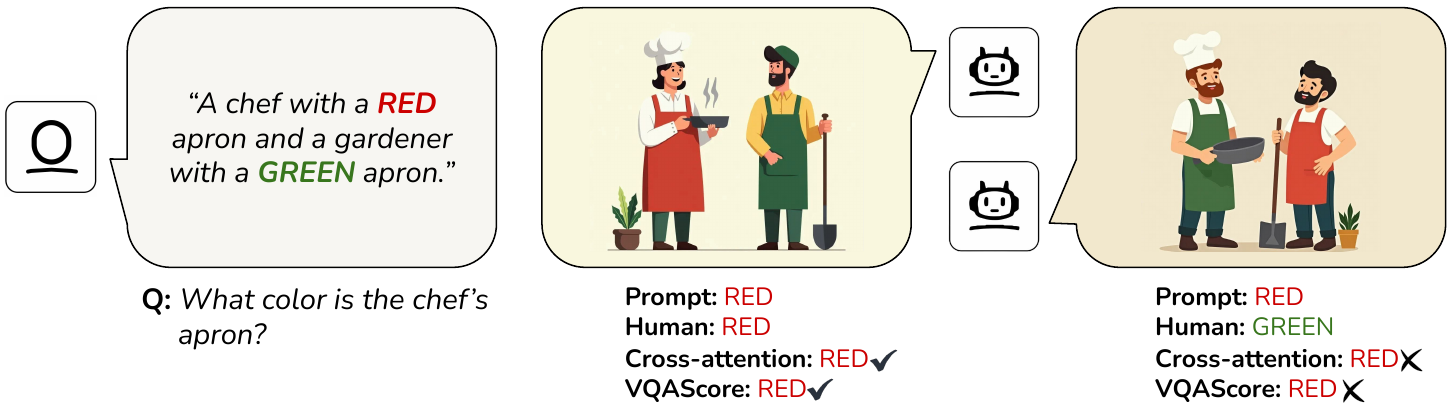}
    \caption{Given the prompt (\textit{left}), two images are generated (\textit{center}, \textit{right}). In the first image, the colors match the prompt (obeyed). In the second image, the model swapped them (disobeyed). For each image, we evaluate whether cross-attention and VQAScore correctly identify the color of the chef's apron.  On the obeyed image, both metrics answer correctly. On the disobeyed image, both metrics still answer the color the prompt asked for, not the color the image shows.}
    \label{fig:intent-vs-realization}
\end{figure}

A faithfulness metric takes the prompt and the image as input, and answers a question about their alignment. There are two ways it can arrive at an answer: it can look at the image and read off the answer, or it can look at the prompt and answer based on what the prompt asked for. We say the model \emph{obeys} the prompt when it renders the requested attributes, and \emph{disobeys} otherwise. On obeyed images, the two strategies give the same answer and the metric looks correct either way. On disobeyed images, only the image-reading strategy catches the mismatch. \Cref{fig:intent-vs-realization} shows an example. The text-to-image models we evaluate follow the prompt 61.8\% to 95.5\% of the time depending on the model and prompt difficulty (\Cref{sec:results}). A metric that quietly relies on the prompt rather than the image will therefore score in that same range on aggregate, and its agreement with human annotators will look strong, even though it fails on exactly the cases where a faithfulness check is most needed. Our audit covers person subjects on subject-attribute binding tasks across three text-to-image models.

A check like this has a precedent: the NLP community ran the analogous check on sequence attention \citep{jain2019attention, wiegreffe2019attention, serrano2019attention}. Whether attention is interpretable remains contested, but the methodological point is settled -- baseline choice determines what one can conclude about a signal. The vision community has adopted cross-attention as an interpretability primitive without the analogous check, which is what we do here across three metric families.

In this work, we:
\begin{itemize}
    \item Introduce the prompt-only baseline, a lightweight diagnostic that predicts alignment from the prompt alone, and show three widely used faithfulness metrics (Causal Relevance, cross-attention, VQAScore with BLIP-VQA-base) across three text-to-image models do not reliably measure image-prompt agreement.
    \item Perform an exhaustive sweep and architectural taxonomy of cross-attention in a Multimodal Diffusion Transformer (MMDiT): 1,824 head-layer-timestep-quartile combinations (456 head-layer cells $\times$ 4 denoising quartiles).
    \item Release an attention extraction pipeline for MMDiT models that recovers per-head, per-layer, per-timestep attention despite fused-kernel optimizations.\footnote{Code, data, and analysis scripts are available at {https://github.com/malkarichayan1/Text-To-Image-Generation-Intent-Audit} for reproducibility.}
\end{itemize}
\section{Related Work}
\label{sec:related_work}

\paragraph{Cross-attention interpretability in text-to-image models.} Text-to-image diffusion models condition image generation on prompt tokens across multiple denoising steps, with cross-attention linking each text token to spatial regions of the image being generated. \citet{tang2022daam} propose Diffusion Attentive Attribution Maps (DAAM), which use cross-attention to identify how each word in a prompt influences regions of an image generated by Stable Diffusion. \citet{chefer2023attendandexcite} propose Attend-and-Excite, which guides generation by strengthening the activation of neglected subject tokens during inference. \citet{hertz2022prompttoprompt} propose Prompt-to-Prompt, which edits images in a controlled manner by manipulating cross-attention while preserving overall image structure. These works establish cross-attention as causally manipulable, not as a reliable read-out of what was generated: editing attention can change the generated image without meaning that reading attention tells you what it contains.

\paragraph{Attention, faithfulness, and sanity checks for interpretability.} In NLP, \citet{jain2019attention} argue attention weights are not valid explanations, since different distributions can yield similar predictions; \citet{wiegreffe2019attention} counter that this depends on how explanation and attention are defined and evaluated; \citet{serrano2019attention} find attention captures relevant features but not consistently. The substantive question is unresolved, but the methodological point is settled: baseline choice determines what can be concluded about a signal -- the principle we apply to vision. Separately, \citet{adebayo2018sanity} test whether saliency maps represent the models they claim to interpret, showing interpretability techniques can produce visually similar outputs even after model parameters are randomized -- highlighting the need for controls that would break a signal if the technique were doing what it claims. We follow this template and construct a control for text-to-image faithfulness metrics.

\paragraph{Faithfulness metrics for text-to-image generation.} Faithfulness for text-to-image generation is evaluated by three families of metrics. Causal Relevance \citep{coig2025} scores each attribute in a chain-of-image-generation pipeline on whether it appears at its designated generation step and whether it persists to the final image, using a compositional \emph{lock mechanism} that preserves entities once introduced in the generation chain. We additionally construct and audit a natural cross-attention-based faithfulness metric of our own: aggregating spatial attention mass within detected subject regions to infer subject-attribute binding (\Cref{sec:method:attn_aggregation}), rather than relying on an established prior instance of this exact construction. VQAScore \citep{lin2024vqascore} poses per-attribute yes/no questions to a vision-language model and takes the normalized yes-probability as the score.
\section{Methodology}
\label{sec:method}

\subsection{The audit design}
\label{sec:method:audit}

We audit whether a faithfulness metric predicts what the image actually shows or merely what the prompt asked for. Our audit focuses on attributes that a prompt binds to specific subjects (\emph{e.g.,} \textit{the chef in a red apron} binds the attribute \textit{red apron} to the subject \textit{chef}). For each attribute $a$ mentioned in a prompt and each candidate subject $s \in \mathcal{S} = \{s_1, \dots, s_n\}$, we define three quantities: the \emph{intended subject} $s_{\text{intended}}(a) \in \mathcal{S}$ is the subject the prompt syntactically assigns the attribute to;the human label $y_r(a) \in \mathcal{S}$ is the subject the attribute was rendered 
on, as identified by human annotator $r \in \{1, 2, 3\}$, and $y_{\text{consensus}}(a)$ is the majority label across raters. If the attribute is not rendered on any named 
subject, or the assignment is ambiguous, annotator $r$ assigns a sentinel label (\Cref{sec:setup:annotation}), excluding the attribute from that rater's scored subset $\mathcal{A}_{\text{valid}, r}$. 
A predictor's accuracy for rater $r$ is:

\begin{equation}
\text{Acc}_r(\hat{y}) = \frac{1}{|\mathcal{A}_{\text{valid}, r}|} \sum_{a \in \mathcal{A}_{\text{valid}, r}} \mathbb{I}[\hat{y}(a) = y_r(a)].
\end{equation}

Throughout the paper, we report consensus accuracy as the headline number, adding the per-rater range $[\min_r \text{Acc}_r, \max_r \text{Acc}_r]$ alongside it only when that range spans more than about 3 percentage points, to flag settings where inter-annotator variance is non-negligible. On the \emph{obeyed} subset, where $s_{\text{intended}}(a) = y(a)$, a metric that reads the image and a metric that reads the prompt are indistinguishable. On the \emph{disobeyed} subset, where $s_{\text{intended}}(a) \neq y(a)$, a metric that reads the image can be correct while a metric that reads the prompt cannot. The disobeyed subset is therefore the informative one for auditing faithfulness.
\subsection{Predictors}
\label{sec:method:predictors}

We audit three predictors that differ in what information they use to assign attributes to subjects.

\paragraph{Prompt-only baseline.} We introduce the \emph{prompt-only baseline} $\hat{y}_{\text{prompt}}$, defined as $\hat{y}_{\text{prompt}}(a) = s_{\text{intended}}(a)$. This predictor never looks at the generated image. It predicts the intended subject for every attribute, so its prediction is a copy of the prompt. When the model rendered the attribute on the intended subject, the prediction matches the human label. When the model rendered the attribute on a different subject or not at all, the prediction does not match. The baseline's accuracy on the full evaluation set is therefore the fraction of attributes the model rendered as intended, which we call the obedience rate $\rho$.

\paragraph{Cross-attention.} The cross-attention predictor $\hat{y}_{\text{attn}}$ pools the model's attention maps across timesteps, layers, and heads, and assigns each attribute to the subject whose bounding box receives the most attention mass. The construction is detailed in \Cref{sec:method:attn_aggregation}.

\paragraph{VQAScore.} The VQAScore predictor $\hat{y}_{\text{vqa}}$ asks a VLM a yes/no question about each attribute for each candidate subject's bounding-box crop and assigns the attribute to the subject with the highest normalized yes-probability \citep{lin2024vqascore}.
\subsection{Cross-attention aggregation}
\label{sec:method:attn_aggregation}

We now specify the cross-attention predictor $\hat{y}_{\text{attn}}$. For each attribute, the predictor examines where the model attended during generation and assigns the attribute to the subject whose image region received the most attention mass.

For each denoising timestep $t$, layer $l$, and head $h$, the cross-attention map is $A_{t,l,h} \in \mathbb{R}^{H \times W \times |\mathcal{K}_a|}$, where $H \times W$ is the spatial resolution of the generated image and $\mathcal{K}_a$ is the set of text token indices corresponding to attribute $a$. The value $A_{t,l,h}(u, v, k)$ denotes the attention weight from image position $(u, v)$ to text token $k$ at the specified timestep, layer, and head.

To obtain a single spatial attention map $M_a$ for attribute $a$, we average these per-timestep, per-layer, per-head, per-token maps across a chosen set of timesteps $\mathcal{T}$, layers $\mathcal{L}$, and heads $\mathcal{H}$, generalizing the aggregation schemes used in prior work \citep{tang2022daam, chefer2023attendandexcite, hertz2022prompttoprompt}:
\begin{equation*}
    M_a(u, v) = \frac{1}{|\mathcal{T}||\mathcal{L}||\mathcal{H}||\mathcal{K}_a|} \sum_{t \in \mathcal{T}} \sum_{l \in \mathcal{L}} \sum_{h \in \mathcal{H}} \sum_{k \in \mathcal{K}_a} A_{t,l,h}(u, v, k).
\end{equation*}
Following prior work \citep{chefer2023attendandexcite}, the default aggregation pools across all heads and layers and averages over the first half of the denoising trajectory.

To assign the attribute to a subject, we obtain a bounding box $B_s$ for each candidate subject $s$ using an off-the-shelf object detector \citep{he2017maskrcnn}, and follow \citet{tang2022daam} in taking the subject whose box receives the most attention mass:
\begin{equation*}
    \hat{y}_{\text{attn}}(a) = \arg\max_{s \in \mathcal{S}} \sum_{(u,v) \in B_s} M_a(u, v).
\end{equation*}

FLUX.1-dev uses fused scaled dot-product attention kernels \citep{dao2022flashattention}, which never materialize the full attention matrix and therefore prevent extraction with standard hooks. To enable the taxonomy search below, we contribute an extraction pipeline that recomputes the attention of all 19 double-modality blocks by hand.

\paragraph{Taxonomy search.} The cross-attention predictor above depends on which timesteps, layers, and heads the attention maps are pooled over; each prior work (Section 2) commits to one specific choice, leaving open whether a different aggregation would succeed. We therefore search many aggregations instead: score each by attention mass on subject regions in the easy prompt set, keep the most promising, and evaluate those on a disjoint hard prompt set, so an aggregation that beats the prompt-only baseline there has done so on data it was not chosen for. Search space, selection procedure, and prompt sets: \Cref{sec:setup:taxonomy}.

\section{Experimental Setup}
\label{sec:setup}

\subsection{Models and generation}
\label{sec:setup:models}

We audit three text-to-image models. SDXL \citep{podell2023sdxl} is a UNet-based diffusion model with cross-attention conditioning, and FLUX.1-dev \citep{flux2024} is a Multimodal Diffusion Transformer model; these two are audited for cross-attention faithfulness and, for FLUX.1-dev, VQAScore. SD1.5 is used to generate the multi-step chains audited with Causal Relevance's chain metric in \Cref{sec:results:chain}. All are used from their public checkpoints with fixed random seeds; compute details in Appendix~\ref{app:compute}.
\subsection{Prompt sets}
\label{sec:setup:prompts}

We use two prompt sets in the audit. The \emph{easy set} contains prompts with two to four subjects, drawn from a small vocabulary of occupations and attributes (e.g., "a chef wearing a white hat and a gardener holding a shovel"). The \emph{hard set} contains 100 prompts with four to six subjects, designed to make subject-attribute binding harder for the generator; the specific construction is described in Appendix ~\ref{app:hard_set}. The easy set produced 137 SDXL images and 105 FLUX.1-dev images (105 and 103 respectively pass the count-broken filter of \Cref{sec:setup:annotation}); the hard set produced 100 FLUX.1-dev images. The audit's scored subsets are 43 SDXL, 267 FLUX easy, and 311 FLUX hard attributes; \Cref{tab:taxonomy}'s baseline uses a further-restricted 297-attribute subset for pairing reasons (full reconciliation of all attribute counts across tables in Appendix~\ref{app:counts}).
\subsection{Human annotation}
\label{sec:setup:annotation}

Each generated image is annotated independently by three human raters, who identify which subject each attribute was rendered on (sentinel labels and count-broken filtering: Appendix~\ref{app:sentinels},~\ref{app:count_filter}; consensus by majority vote: Appendix~\ref{app:consensus}). Rater identity is shared across the whole project (raters numbered 1--4); the FLUX hard set was rated by raters 2--4, the other settings by raters 1--3. For SDXL, 32 of 137 images fail the count-broken filter; for FLUX.1-dev, 2 of 105 fail. Inter-annotator agreement is measured by pairwise Cohen's $\kappa$. For SDXL all-rows, one annotator labeled only a small partial subset, so we report a weighted average across the three pairwise values (weighted by pairwise overlap $n$): $\kappa = 0.574$\footnote{Pairwise SDXL kappa: annotator1-vs-annotator2 $=0.369$ ($n=68$), annotator1-vs-annotator3 $=0.292$ ($n=68$), annotator2-vs-annotator3 $=0.682$ ($n=306$).}, rising to $[0.914, 0.924]$ on the count-clean subset; $[0.954, 0.958]$ for FLUX easy; and $[0.889, 0.912]$ for FLUX hard.
\subsection{Metric implementations}
\label{sec:setup:implementations}

\paragraph{Causal Relevance.} We use the CoIG pipeline of \citet{coig2025} without modification. To probe whether Causal Relevance measures faithful step-by-step attribution or reflects the compositional lock mechanism, we audit 100 chains from the Entity Collapse benchmark under three attribution conditions: \emph{real} (the sub-prompt-to-step assignment as generated), \emph{shuffled} (the same assignments permuted), and \emph{substituted} (assignments replaced with unrelated sub-prompts). The same generated images are used across all three conditions; only the attribution changes.

\paragraph{Cross-attention.} Attention maps are extracted using the MMDiT extraction pipeline of \Cref{sec:method:attn_aggregation} for FLUX.1-dev and using standard hooks for SDXL; subject boxes and box-to-subject assignments follow \Cref{sec:setup:annotation}. Default aggregation and the taxonomy search over alternatives are both specified in \Cref{sec:method:attn_aggregation,sec:setup:taxonomy}.

\paragraph{VQAScore.} We use the published version of VQAScore \citep{lin2024vqascore} with BLIP-VQA-base as the VLM, following the cited paper's setup. For each attribute, the question is constructed from a small vocabulary of templates (e.g., "Is the person wearing a red apron?"). The score is computed on each subject's bounding-box crop, and the highest scoring subject is taken as the predicted owner.
\subsection{Evaluation and statistical protocol}
\label{sec:setup:taxonomy}

The taxonomy search of \Cref{sec:method:attn_aggregation} sweeps over 456 head-layer cells (19 layers $\times$ 24 heads) in FLUX.1-dev, evaluated across four denoising quartiles. For each cell, we compute the fraction of the attention map's mass that falls inside subject bounding boxes on the easy prompt set, and rank cells by this quantity. We take the top 10 cells and evaluate their accuracy on the hard prompt set, correcting for the 10 comparisons with Holm-Bonferroni.

We use two-sided exact McNemar tests at $\alpha = 0.05$ to compare two predictors on the same set of attributes, such as cross-attention against the prompt-only baseline. To analyze the disobeyed subset, we use exact binomial tests within strata defined by annotator, and pool across strata with a Poisson-binomial test. The disobeyed subset is small by construction, so per-stratum tests on it are underpowered. Any pooled result on the disobeyed subset is flagged as exploratory in \Cref{sec:results}.
\section{Results}
\label{sec:results}

We audit each metric family in turn: Causal Relevance (\Cref{sec:results:cr}), cross-attention (\Cref{sec:results:attention,sec:results:baseline,sec:results:taxonomy}), and VQAScore (\Cref{sec:results:vqa}). Two secondary checks on the disobeyed subset and an independent chain metric (\Cref{sec:results:disobeyed,sec:results:chain}) corroborate the main findings.

\subsection{Causal Relevance under three attribution conditions}
\label{sec:results:cr}

We ask whether Causal Relevance’s persistence signal reflects faithful step-level attribution or the compositional lock that preserves entities once they enter the chain. Under the three attribution conditions defined in \Cref{sec:setup:implementations}, persistence is 0.837 for Real (296 claims), 0.845 for Shuffled (271 claims), and 0.000 for Substituted. Of Real's 296 claims, 271 have a non-trivial shuffled counterpart (the remaining 25 permute to their own original step and are dropped from Shuffled to keep the conditions distinct). Restricted to those 271 shared claims, Real and Shuffled persistence is identical (0.845 in both, McNemar $b=c=0$, $p = 1.0$): this is a structural, not merely empirical, result, since persistence is looked up from each claim's final generation step, which is the same lookup for the Real and Shuffled manifests for a given claim, so the two conditions cannot disagree on this metric by construction. Real's overall 0.837 is lower only because it additionally includes those 25 claims without a Shuffled counterpart (persistence 0.76 among them), not because Real and Shuffled disagree on any claim they share. Appears-at-step is 1.00 for Real, 0.38 for Shuffled, and 0.00 for Substituted ($p \approx 9 \times 10^{-50}$). Persistence is the confounded component---tokens that survive tend to survive regardless of step label---so Real and Shuffled only separate on appears-at-step.
\subsection{Cross-attention accuracy and specificity controls}
\label{sec:results:attention}

We first establish that cross-attention carries an attribute-specific signal before auditing it against the prompt-only baseline. \Cref{tab:attention_chance} reports cross-attention accuracy on FLUX.1-dev. Accuracy exceeds chance for all three subject counts, with per-count McNemar $p < 0.0001$.

\begin{table}[htb]
\centering
\caption{Cross-attention accuracy on FLUX.1-dev easy set, by number of subjects $n$. Chance is $1/n$.}
\label{tab:attention_chance}
\begin{tabular}{lccc}
\toprule
$n$ & Accuracy & Chance & McNemar $p$ \\
\midrule
2 & 97.4\% & 50.0\% & $<0.0001$ \\
3 & 95.7\% & 33.3\% & $<0.0001$ \\
4 & 72.5\% & 25.0\% & $<0.0001$ \\
\bottomrule
\end{tabular}
\end{table}

\Cref{tab:attention_specificity} reports three specificity controls. The within-image attribute-map swap replaces the true attention map with a map from a different attribute in the same image. Two discriminant controls compare cross-attention against alternative predictors on the same rows: the largest-bounding-box heuristic assigns each attribute to the largest detected subject, and the CLIPScore predictor assigns each attribute to the subject with the highest CLIPScore.

\begin{table}[htb]
\centering
\caption{Cross-attention compared to three specificity controls on FLUX.1-dev. Attention and Control are accuracy (\%).}
\label{tab:attention_specificity}
\begin{tabular}{lcccc}
\toprule
Control & Set & Attention & Control & McNemar $p$ \\
\midrule
Attribute-map swap & Easy & 84.6\% & 11.4\% & $\approx 10^{-27}$ \\
Attribute-map swap & Hard & 42.8\% & 13.5\% & $\approx 4 \times 10^{-13}$ \\
Largest-box heuristic & Easy & 85.0\% & 35.0\% & $\approx 10^{-37}$ \\
CLIPScore predictor & Easy & 85.8\% & 68.2\% & $4.3 \times 10^{-10}$ \\
CLIPScore predictor & Hard & 42.8\% & 37.0\% & $0.044$ \\
\bottomrule
\end{tabular}
\end{table}
\subsection{Cross-attention against the prompt-only baseline}
\label{sec:results:baseline}

We now compare cross-attention against the prompt-only baseline on the same rows. \Cref{tab:prompt_baseline} reports cross-attention and the prompt-only baseline on the same rows across three model-and-prompt-set combinations. SDXL is evaluated only on the easy set. Its generation quality on multi-subject scenes is not sufficient to run the audit on the hard set. The baseline exceeds cross-attention in all three combinations.

\begin{table}[htb]
\centering
\caption{Cross-attention compared to the prompt-only baseline. Values in the Cross-attention and Baseline columns are accuracy (\%), and Margin is baseline minus cross-attention accuracy. The FLUX.1-dev Easy row reports consensus; the SDXL and FLUX.1-dev Hard rows report per-annotator ranges, since no consensus row is computed for those settings here.}
\label{tab:prompt_baseline}
\begin{tabular}{llcccc}
\toprule
Model & Prompt set & Cross-attention & Baseline & Margin & McNemar $p$ \\
\midrule
SDXL\footnotemark{} & Easy & 40.0--54.0\% & 61.8--76.2\% & +22 to +29 & $0.013$--$0.031$ \\
FLUX.1-dev & Easy & 85.8\% & 95.5\% & +10 & $1.29 \times 10^{-5}$ \\
FLUX.1-dev & Hard & 42.0--43.0\% & 77.0--80.0\% & +35 to +38 & $10^{-23}$--$10^{-21}$ \\
\bottomrule
\end{tabular}
\end{table}
\footnotetext{McNemar runs on the post-filter scored subset $n_{\text{scored}}$, which varies sharply by annotator: 35 (annotator1), 63 (annotator2), 55 (annotator3), 43 (consensus) --- not the raw 306 labeled images.}
\subsection{Taxonomy search over cross-attention aggregations}
\label{sec:results:taxonomy}

If a specific aggregation of cross-attention beats the baseline on hard prompts, the main finding would be an artifact of our default aggregation, so we search the aggregation space to check. \Cref{tab:taxonomy} reports the taxonomy search across the 456 head-layer cells of FLUX.1-dev's double-modality transformer blocks. Three axes of the aggregation choice are shown: the block depth at which attention is pooled, the accuracy of a single head against the accuracy pooled across a band of heads, and the denoising quartile over which attention is averaged. The final row names the best of the top 10 cells by selection score (in-box mass on the easy set); Holm-Bonferroni-corrected significance for all 10 cells against both the baseline and misbound tests is reported in Appendix~\ref{app:holm}.

\begin{table}[htb]
\centering
\caption{Taxonomy search over cross-attention aggregations in FLUX.1-dev. Values in the Easy and Hard columns are accuracy (\%). None of the top 10 cells significantly outperforms the prompt-only baseline on the hard set after Holm-Bonferroni correction.}
\label{tab:taxonomy}
\begin{tabular}{lccc}
\toprule
Axis & Group & Easy & Hard \\
\midrule
\multirow{3}{*}{Layer band} & Early (blocks 0--6) & 67.3\% & 34.7\% \\
& Middle (blocks 7--12) & 83.8\% & 42.4\% \\
& Late (blocks 13--18) & 85.4\% & 44.4\% \\
\midrule
Per-head (mean) & Single head, band-pooled layers & 42.9\% & 24.5\% \\
\midrule
\multirow{4}{*}{Timestep quartile} & 0--25\% & 84.6\% & 44.1\% \\
& 25--50\% & 84.6\% & 44.1\% \\
& 50--75\% & 85.0\% & 44.8\% \\
& 75--100\% & 85.0\% & 45.1\% \\
\midrule
Top 10 cells (best, by selection score) & Layer 18, head 3 & --- & --- \\
Prompt-only baseline & --- & --- & 79.5\%\footnotemark{} \\
\bottomrule
\end{tabular}
\end{table}
\footnotetext{Deliberately not the 80.1\% consensus baseline reported elsewhere (\Cref{tab:vqa,tab:prompt_baseline}): the Holm-corrected test in Appendix~\ref{app:holm} pairs each cell against the baseline on that cell's own rows, so this baseline is recomputed on the same 297-attribute subset the cells are evaluated on. Reconciliation of all attribute counts in Appendix~\ref{app:counts}.}
\subsection{VQAScore compared to cross-attention and the baseline}
\label{sec:results:vqa}

We ask whether VQAScore reads the image or shares the cross-attention failure mode. \Cref{tab:vqa} reports VQAScore (with BLIP-VQA-base as the VLM), cross-attention, and the prompt-only baseline on FLUX.1-dev. On the disobeyed subset of each prompt set, VQAScore reaches 58.3\% (7 of 12) on the easy set and 41.9\% (26 of 62) on the hard set.

\begin{table}[htb]
\centering
\caption{VQAScore (BLIP-VQA-base) compared to cross-attention and the prompt-only baseline on FLUX.1-dev. Values in the Cross-attention, VQAScore, and Baseline columns are accuracy (\%) under consensus labels. Attributes is the scored subset the percentages are computed over (Appendix~\ref{app:counts}).}
\label{tab:vqa}
\begin{tabular}{lcccccc}
\toprule
Prompt set & Attributes & \makecell{Cross-\\attention} & VQAScore & Baseline & \makecell{VQA vs.\\ attn $p$} & \makecell{VQA vs.\\ baseline $p$} \\
\midrule
Easy & 267 & 85.8\% & 83.5\% & 95.5\% & $0.210$ & $1.83 \times 10^{-6}$ \\
Hard & 311 & 42.8\% & 44.7\% & 80.1\% & $0.263$ & $3.5 \times 10^{-19}$ \\
\bottomrule
\end{tabular}
\end{table}
\subsection{Cross-attention on the disobeyed subset}
\label{sec:results:disobeyed}

The disobeyed subset is the direct test: on these attributes a prompt-reader and an image-reader must disagree. On the disobeyed subset of the FLUX.1-dev hard set, cross-attention does not reach significance under the per-stratum binomial test vs.\ chance, for any annotator; pooling across strata (exploratory Poisson-binomial construction) gives $p \approx 0.03$. Inter-annotator agreement on this subset stays high ($\kappa \in [0.867, 0.905]$), so the weak signal is a property of the metric, not of the labels. Full per-stratum breakdown in Appendix~\ref{app:disobeyed}.
\subsection{Convergent evidence from an independent chain metric}
\label{sec:results:chain}

As an independent check, we ask whether an attention-based chain metric from prior work also fails when its attention component is replaced with noise. Replacing the attention component of \citet{coig2025}'s chain-level metric with random noise preserves its discrimination ($p = 0.0117$ vs.\ $p = 0.0039$ for the original, on Real vs.\ Shuffled hard), so that metric's power comes from CLIPSeg segmentation deltas, not attention. Full setup in Appendix~\ref{app:chain_metric}.
\section{Discussion}
\label{sec:discussion}

\paragraph{The lock mechanism explains the Causal Relevance result.} \Cref{sec:results:cr}'s structural agreement between Real and Shuffled on persistence is consistent with the compositional lock preserving entities once they enter the generation chain, regardless of which step is credited with introducing them: persistence is a property of the pipeline, not a signal of faithful step-level attribution. Substituted collapses to zero because substituted attributes never enter the chain, and the lock has nothing to hold. Together, these show Causal Relevance is not a faithfulness metric in the intended sense; it measures whether entities were introduced somewhere in the generation.

\paragraph{Cross-attention is attribute-specific but not aggregation-robust.} Cross-attention carries a genuine attribute-specific signal: swapping an attribute's map for a different attribute's map degrades accuracy below chance, and cross-attention outperforms both a largest-box heuristic and a CLIPScore predictor (which shares our box-assignment's CLIP checkpoint, so part of that comparison's agreement is architectural). This signal is nonetheless not diagnostic of what the model actually rendered: no aggregation of cross-attention we tested beats the trivial prompt-only baseline on hard prompts.

\paragraph{Faithfulness metrics track intent, not realization.} The prompt-only baseline beats both cross-attention (\Cref{sec:results:baseline}) and VQAScore (\Cref{sec:results:vqa}) across every setting tested; Causal Relevance fits the same pattern. All three metric families track what the prompt asked for rather than what the image rendered, predicting as if the model had followed the prompt on exactly the cases where it did not. Both VQAScore (26 of 62 correct on misbound hard attributes) and cross-attention (modest above-chance in the pooled analysis) show some sensitivity to rendered content, but not enough for either to outperform a predictor that ignores the image. Our VQAScore evaluation uses BLIP-VQA-base; whether stronger VLMs avoid this failure is an open question this audit does not address.

\paragraph{Causal manipulability is not observational reliability.} Cross-attention is causally involved in generation \citep{chefer2023attendandexcite, hertz2022prompttoprompt}, but this does not imply that reading it tells us what got rendered: causal leverage concentrated in one window can go undetected by an observational sweep that averages across the trajectory, and our taxonomy sweep across denoising quartiles found flat performance regardless.

\paragraph{The disobeyed subset and chain metric analyses confirm attention is not diagnostic.} Two secondary checks point the same way. On the disobeyed subset (Appendix~\ref{app:disobeyed}), cross-attention does not clear significance under the metric's native, per-stratum test for any annotator, though inter-annotator agreement stays high -- so the weak signal is a property of the metric, not the labels. On the chain metric (\Cref{sec:results:chain}), replacing cross-attention with random noise preserved discrimination, so that metric's power comes from CLIPSeg segmentation deltas, not attention. Neither secondary analysis is driven by attention, reinforcing that attention tracks intent rather than realization.

\paragraph{Scope.} Our audit covers person subjects on subject-attribute binding tasks across three text-to-image models. Whether the pattern holds for other subject types (e.g., objects, animals), other alignment tasks, or other VLM backbones for VQAScore is an open question this work does not address.
\section{Conclusion}
\label{sec:conclusion}

We audit three faithfulness metric families and find that none of them measures the image-prompt agreement they are meant to measure: Causal Relevance tracks the generation pipeline's compositional lock, not step-level attribution; cross-attention and VQAScore agree with human judgment in aggregate but are matched, on every setting tested, by a predictor that assigns each attribute to its intended subject without looking at the image.
Using an attention extraction pipeline we contribute for MMDiT models, an exhaustive search over cross-attention aggregations across head, layer, and denoising timestep does not rescue it.
This failure was invisible under baselines used previously (chance, positional heuristics, attention scrambling), which pass regardless of whether a metric reads the image or the prompt; the prompt-only baseline is the first check whose result depends on that distinction.

\bibliographystyle{plainnat}
\bibliography{references}

\appendix
\appendix

\section{Additional experimental setup details}
\label{app:setup}

\subsection{Compute}
\label{app:compute}
Generation and cross-attention capture for FLUX use a single NVIDIA A100 (40GB). Causal Relevance (\Cref{sec:results:cr}) is evaluated against the hosted Gemini API and requires no local GPU. VQAScore evaluation runs on CPU.

\subsection{Hard set construction}
\label{app:hard_set}
The hard set is constructed along three dimensions that stress the generator's binding ability: same-type attribute confusions (multiple subjects wearing the same category of attribute in different variants, e.g., two aprons in different colors), attribute-subject prior conflicts (bindings that contradict semantic priors, e.g., a chef in a cycling helmet), and near-duplicate subjects (visually or semantically similar subjects in the same scene, e.g., a chef and a baker). The hard set is designed to lower the generator's obedience rate, yielding a larger disobeyed subset for the audit.

\subsection{Sentinel labels}
\label{app:sentinels}
For every attribute mentioned in the prompt, each rater identifies which subject in the image the attribute was rendered on. If the attribute cannot be cleanly assigned to a single subject, the rater selects one of four sentinel labels: \emph{absent} (the attribute is not present in the image), \emph{none} (the attribute is present but not on any of the named subjects), \emph{shared} (the attribute is present on more than one subject), or \emph{unclear} (the rater cannot determine the assignment with confidence). Attributes marked with any sentinel label are excluded from the scored subset $\mathcal{A}_{\text{valid}}$.

\subsection{Count-broken filter and box assignment}
\label{app:count_filter}
Boxes are produced by Mask R-CNN \citep{he2017maskrcnn}, retaining detections labeled \emph{person} with score at least 0.7. An image is retained only if the detector returns exactly $n$ persons for a prompt with $n$ named subjects. On the retained images, each detected box is assigned to a specific subject by computing CLIP \citep{radford2021clip} similarity between each cropped box and each subject noun (formatted as "a photo of a [subject]"), and solving the resulting one-to-one assignment problem with the Hungarian algorithm.

\subsection{Consensus construction}
\label{app:consensus}
For each attribute, we construct a consensus label from the three rater annotations by majority vote. On the hard set, 357 of 409 attributes receive a unanimous label from all three raters, 48 receive a 2-of-3 majority label, and 4 have no majority and are excluded.

\subsection{Holm-corrected significance for the top 10 taxonomy cells}
\label{app:holm}
\Cref{tab:holm} reports the full top-10 ranking from the taxonomy search of \Cref{sec:results:taxonomy}, with Holm-Bonferroni-corrected p-values (correcting across the $k=10$ cells, separately for each test) for both the baseline test (cell accuracy vs.\ the prompt-only baseline) and the misbound test (cell accuracy vs.\ chance on the misbound subset). Every cell beats the prompt-only baseline after correction, but in the wrong direction (cell accuracy is below baseline accuracy in every case). No cell clears chance on the misbound subset after correction.

\begin{table}[htb]
\centering
\caption{Top 10 head-layer cells by selection score (in-box mass on the easy set), with Holm-Bonferroni-corrected p-values for the baseline and misbound tests on the hard set.}
\label{tab:holm}
\begin{tabular}{ccccccc}
\toprule
Rank & Layer & Head & Baseline raw $p$ & Baseline Holm $p$ & Misbound raw $p$ & Misbound Holm $p$ \\
\midrule
1 & 18 & 3 & $3.772\times10^{-24}$ & $3.018\times10^{-23}$ & $0.3335$ & $0.7230$ \\
2 & 18 & 4 & $1.590\times10^{-22}$ & $7.950\times10^{-22}$ & $0.1446$ & $0.7230$ \\
3 & 18 & 21 & $4.814\times10^{-24}$ & $3.369\times10^{-23}$ & $0.1446$ & $0.7230$ \\
4 & 18 & 10 & $2.079\times10^{-24}$ & $2.079\times10^{-23}$ & $0.3335$ & $0.7230$ \\
5 & 18 & 0 & $3.812\times10^{-21}$ & $1.175\times10^{-20}$ & $0.02462$ & $0.1970$ \\
6 & 18 & 9 & $9.347\times10^{-20}$ & $9.347\times10^{-20}$ & $0.005372$ & $0.05372$ \\
7 & 17 & 7 & $2.938\times10^{-21}$ & $1.175\times10^{-20}$ & $0.04759$ & $0.3331$ \\
8 & 18 & 14 & $3.223\times10^{-24}$ & $2.900\times10^{-23}$ & $0.2272$ & $0.7230$ \\
9 & 14 & 7 & $7.033\times10^{-23}$ & $4.220\times10^{-22}$ & $0.08587$ & $0.5152$ \\
10 & 16 & 19 & $8.427\times10^{-21}$ & $1.685\times10^{-20}$ & $0.01190$ & $0.1071$ \\
\bottomrule
\end{tabular}
\end{table}

\subsection{Attribute-count reconciliation across tables}
\label{app:counts}
Three different attribute counts appear across the paper's tables and the FLUX hard set: 405 attributes carry a consensus label (\Cref{app:consensus}); of these, 311 are in the scored subset $\mathcal{A}_{\text{valid}}$ used to compute the headline accuracy numbers in \Cref{tab:vqa,tab:prompt_baseline} (the other 94 carry a sentinel label -- \Cref{app:sentinels} -- or fall on a count-broken image); and \Cref{tab:taxonomy}'s prompt-only baseline is recomputed on a further-restricted 297-attribute subset, paired to the taxonomy search's own attention captures (\Cref{sec:setup:taxonomy}), specifically because that table's Holm-corrected significance test pairs each searched cell against the baseline on that cell's own rows. For SDXL, the analogous scored count is 43 under consensus (35--63 across individual annotators; \Cref{tab:prompt_baseline}'s footnote). The FLUX easy set's 267 attributes are already the scored count.

\section{Additional results}
\label{app:results}

\subsection{Cross-attention on the disobeyed subset}
\label{app:disobeyed}
\Cref{tab:disobeyed} reports cross-attention accuracy on the disobeyed subset of the FLUX.1-dev hard set (\Cref{sec:results:disobeyed}), broken down by number of subjects $n$. The per-stratum tests are exact binomial tests vs.\ chance and are the disobeyed-subset script's native output; none reach significance for any annotator. The pooled row is a construction, not that script's native output: it reuses the Poisson-binomial pooling routine from the taxonomy search (\Cref{sec:setup:taxonomy}) to combine the per-stratum results across strata, and is flagged as exploratory because tests within a single annotator's data are underpowered.

\begin{table}[htb]
\centering
\caption{Cross-attention on the disobeyed subset of the FLUX.1-dev hard set, by $n$ and pooled. Per-stratum cells report per-annotator ranges (annotator2/3/4); the pooled row's headline $p$ is the consensus pooled value, with per-annotator pooled values in the accompanying footnote.}
\label{tab:disobeyed}
\begin{tabular}{ccccc}
\toprule
$n$ & Attributes & Cross-attention & Chance & Significance \\
\midrule
4 & 1--5 & 40.0\% to 100.0\% & 25.0\% & $p = 0.25$ to $0.44$ \\
5 & 32--37 & 27.3\% to 29.7\% & 20.0\% & $p = 0.10$ to $0.20$ \\
6 & 27--31 & 25.8\% to 27.6\% & 16.7\% & $p = 0.10$ to $0.15$ \\
\midrule
All & 61--73 & 27.9\% to 29.0\% & 18.5\% to 18.9\% & Pooled $p \approx 0.03$\footnotemark{} (exploratory) \\
\bottomrule
\end{tabular}
\end{table}
\footnotetext{Per-annotator pooled $p$: annotator2 $=0.052$, annotator3 $=0.034$, annotator4 $=0.027$, consensus $=0.029$. Annotator3, annotator4, and consensus reach $p<0.05$; annotator2 is borderline.}

\subsection{Convergent evidence from an independent chain metric}
\label{app:chain_metric}
On the chain-level metric of \citet{coig2025}, which combines cross-attention with CLIPSeg-derived segmentation deltas, we replace the attention component with random noise and rerun the Real vs.\ Shuffled comparison (\Cref{sec:results:chain}), on a separate corpus from the 100-chain Entity Collapse audit of \Cref{sec:results:cr}: freshly generated SD1.5 chains (distinct real/shuffled/substituted/attention-scrambled attribution conditions), generated on a Kaggle-assigned NVIDIA T4 or P100 GPU (Kaggle does not allow picking one ahead of time), for consistency with \citet{coig2025}'s original chain-metric setup. Discrimination is preserved: the noise-substituted metric produces $p = 0.0117$ on the Real vs.\ Shuffled (hard) contrast, compared with $p = 0.0039$ for the original metric. The analysis is restricted to the $\approx$30\% (22/74) of chain images where CLIPSeg detects the attribute.

\end{document}